\documentclass[11pt,a4paper]{article}

\usepackage[a4paper,margin=1in]{geometry}
\usepackage[T1]{fontenc}
\usepackage{lmodern}
\usepackage{microtype}

\usepackage[round,authoryear]{natbib}

\usepackage{authblk}

\usepackage{amsmath,amssymb,amsfonts,amsthm}
\usepackage{bm}
\usepackage{mathtools}
\usepackage{dsfont}
\usepackage{bbm}

\usepackage{graphicx}
\usepackage{sidecap}
\usepackage{caption}
\usepackage{subfig}
\usepackage{booktabs}
\usepackage{multirow}
\usepackage{array}
\usepackage{float}
\usepackage{wrapfig}
\usepackage{adjustbox}

\usepackage{algorithm}
\usepackage{algpseudocode}

\usepackage{tikz}
\usepackage{pgfplots}
\usepackage{pgffor}
\usetikzlibrary{pgfplots.colormaps}

\tikzset{>=latex}
\pgfplotsset{compat=1.17}

\usepackage{xcolor}
\usepackage[normalem]{ulem}
\usepackage{enumitem}

\usepackage{url}
\usepackage{breakcites}
\usepackage{xargs}
\usepackage{ifthen}
\usepackage{xparse}

\usepackage{hyperref}
\usepackage[capitalize,noabbrev]{cleveref}

\newcolumntype{R}[2]{%
    >{\adjustbox{angle=#1,lap=\width-(#2)}\bgroup}%
    l%
    <{\egroup}%
}
\newcommand*\rot{\multicolumn{1}{R{90}{1em}}}

\theoremstyle{plain}
\newtheorem{theorem}{Theorem}[section]
\newtheorem{proposition}[theorem]{Proposition}
\newtheorem{lemma}[theorem]{Lemma}

\theoremstyle{definition}

\newtheorem{assumption}[theorem]{Assumption}

\theoremstyle{remark}

\newcommand{\rmd}{\mathrm{d}}
\newcommand{\eqsp}{\,}
\newcommand{\eqdef}{:=}

\newcommand{\ball}[2]{\operatorname{B}_{#2}(#1)}

\def\rset{\mathbb{R}}
\def\rsetpos{\mathbb{R}_{+}}
\def\nset{\mathbb{N}}

\NewDocumentCommand{\pset}{m O{}}{\IfValueTF{#2}{\mathcal{P}_{#2}(#1)}{\mathcal{P}\left(#1\right)}}
\NewDocumentCommand{\csp}{m m o}{\IfValueTF{#3}{\mathcal{C}^{#1}\left(#2; #3\right)}{\mathcal{C}^{#1}\left(#2\right)}}
\NewDocumentCommand{\lpsp}{m m o}{\IfValueTF{#3}{\mathcal{L}_{#1}\left(#2; #3\right)}{\mathcal{L}_{#1}\left(#2\right)}}

\NewDocumentCommand{\gaussiand}{m m o}{\IfValueTF{#3}{\psi\left[#1; #2\right]}{\mathcal{N}\left(#1; #2\right)}\IfValueT{#3}{\left(#3\right)}}
\NewDocumentCommand{\unif}{m o}{\IfValueTF{#2}{\mathcal{U}_{#1}\left(#2\right)}{\mathcal{U}_{#1}}}
\NewDocumentCommand{\PP}{o o}{\mathbb{P}\IfValueTF{#1}{_{#1}}{}\IfValueTF{#2}{\left(#2\right)}{}}
\newcommand{\PE}[2]{\mathbb{E}_{#1}\left[#2\right]}

\newcommand{\CPE}[3]{\mathbb{E}_{#1}\left[#3 \middle | #2\right]}

\newcommand{\brownvar}[1]{\operatorname{B}_{t}}
\newcommand{\dbrown}[1]{\rmd\!\operatorname{B}_{#1}}
\newcommand{\daltbrown}[1]{\rmd\!\tilde{\operatorname{B}}_{#1}}

\newcommand{\law}[1]{\mathrm{Law}\left(#1\right)}

\NewDocumentCommand{\dirac}{m o}{\delta_{#1}\IfValueTF{#2}{\left(#2\right)}{}}

\def\idm{\operatorname{I}}
\NewDocumentCommand{\indi}{m o}{\mathds{1}_{#1}\IfValueTF{#2}{\left(#2\right)}{}}

\NewDocumentCommand{\bmetric}{s m m}{%
  \IfBooleanTF{#1}
    {\rho_{b^\star}\!\left(#2,#3\right)} 
    {\rho_{b}\!\left(#2,#3\right)}       
}
\NewDocumentCommand{\normp}{m o}{\left\|#1\right\|_{#2}}

\NewDocumentCommand{\wasserstein}{O{} O{} m m}{%
  \mathcal{W}_{#1}%
  \IfNoValueF{#2}{^{#2}}%
  \!\left(#3,#4\right)%
}

\def\bwdstate{\overleftarrow{\operatorname{X}}}

\def\fwdstate{\overrightarrow{\operatorname{X}}}

\def\pf{{\operatorname{p}}}
\def\pb{\overleftarrow{\operatorname{p}}}
\newcommand{\scalefn}[1]{\operatorname{s}_{#1}}

\NewDocumentCommand{\noisefn}{o}{\sigma\IfValueT{#1}{_{#1}}}
\NewDocumentCommand{\dnoisefn}{o}{\dot{\sigma}_{#1}}
\NewDocumentCommand{\fwdmarg}{m o}{\pf_{#1}\IfValueTF{#2}{(#2)}{}}
\NewDocumentCommand{\tiltedfwdmarg}{m m o}{\pf^{#1}_{#2}\IfValueTF{#3}{(#3)}{}}
\newcommandx{\fwdtrans}[4][3=,4=]{\ifthenelse{\equal{#3}{}}{\pf_{#2|#1}}{\pf_{#2|#1}\left(#4|#3\right)}}
\newcommandx{\bwdmarg}[2][2=]{\ifthenelse{\equal{#2}{}}{\pb_{#1}}{\pb_{#1}\left(#2\right)}}
\NewDocumentCommand{\bwdpostmarg}{m o O{\lmeas}}{\pb_{#1}^{#3}\IfValueTF{#2}{(#2)}{}}
\NewDocumentCommand{\bwdkern}{m m o o}{\overleftarrow{\operatorname{P}}_{#2|#1}\IfValueTF{#3}{(#4|#3)}{}}
\NewDocumentCommand{\tiltedbwdkern}{m m m o o}{\overleftarrow{\operatorname{P}}^{#1}_{#3|#2}\IfValueTF{#4}{(#5|#4)}{}}
\NewDocumentCommand{\approxtiltedbwdkern}{m m m o o}{\widetilde{\overleftarrow{\operatorname{P}}}^{#1}_{#3|#2}\IfValueTF{#4}{(#5|#4)}{}}
\NewDocumentCommand{\doobh}{m o}{\nabla_z\log G_{#1}\IfValueT{#2}{\left(#2\right)}}

\newcommand{\nofrac}[2]{#1 / #2}
\def\scoreparam{\theta}

\NewDocumentCommand{\scorenet}{o O{\scoreparam}}{\operatorname{s}_{#2}\IfValueTF{#1}{(#1)}{}}
\NewDocumentCommand{\denoisernet}{o O{\scoreparam}}{\operatorname{D}_{#2}\IfValueTF{#1}{\left(#1\right)}{}}
\NewDocumentCommand{\pdata}{o}{\operatorname{p}_{\operatorname{data}}\IfValueTF{#1}{(#1)}{}}

\NewDocumentCommand{\tiltedpdata}{m o}{\operatorname{p}^{#1}\IfValueTF{#2}{(#2)}{}}

\NewDocumentCommand{\genstate}{O{\fwdmarg{\infty}} O{\scoreparam}}{\overleftarrow{\operatorname{X}}^{#2, #1}}
\def\ddpm{\textsc{DDPM}}
\def\dps{\textsc{DPS}}

\def\state{\operatorname{X}}
\def\lmeas{\operatorname{y}}

\NewDocumentCommand{\lik}{O{\lmeas} o}{\ell^{#1}\IfValueTF{#2}{\left(#2\right)}{}}
\NewDocumentCommand{\filter}{m o}{\phi_{#1}\IfValueTF{#2}{\left(#2\right)}{}}
\NewDocumentCommand{\empfilter}{m o O{N}}{\phi_{#1}^{#3}\IfValueTF{#2}{\left(#2\right)}{}}

\NewDocumentCommand{\pred}{o o O{}}{\operatorname{q}_{#3} \IfValueTF{#1}{\IfValueTF{#2}{(#2 \mid #1)}{(\cdot \mid #1)}}{}}
\NewDocumentCommand{\logits}{o O{}}{\operatorname{\ell}_{#2} \IfValueTF{#1}{(#1)}{}}
\NewDocumentCommand{\clf}{o O{}}{\mathbf{q}_{#2} \IfValueTF{#1}{(#1)}{}}
\NewDocumentCommand{\ShEnt}{o}{\mathrm{H}\left(#1\right)}
\NewDocumentCommand{\drift}{o}{f \IfValueTF{#1}{(#1)}{}}
\NewDocumentCommand{\diffusion}{o}{g \IfValueTF{#1}{(#1)}{}}
\NewDocumentCommand{\bwddrift}{o}{\bar f \IfValueTF{#1}{(#1)}{}}
\NewDocumentCommand{\bwddiffusion}{o}{\bar g \IfValueTF{#1}{(#1)}{}}
\NewDocumentCommand{\classregion}{m o}{\mathcal{C}_{#1}\IfValueT{#2}{^{#2}}}
\NewDocumentCommand{\naivesmclf}{m o}{\operatorname{g}_{\operatorname{base}}(#1)}
\NewDocumentCommand{\naivesmprobit}{m o o}{\operatorname{p}\IfValueTF{#2}{_{#2}}{}(#1)}

\NewDocumentCommand{\inverrf}{o}{\Phi^{-1}\IfValueT{#1}{\left(#1\right)}}
\NewDocumentCommand{\certR}{m m}{\operatorname{R}_{\operatorname{cert}}(#1\IfValueT{#2}{; #2})}

\newcommand{\param}{\theta}
\newcommand{\discrspace}{\mathcal{Y}}
\newcommand{\Id}{\mathbf{I}}

\newcommand{\rme}{\mathrm{e}}

\newcommand{\ora}{\overrightarrow}

\newcommand{\Normal}{\mathcal{N}}

\NewDocumentCommand{\pot}{o}{\Psi\IfValueTF{#1}{\left(#1\right)}{}}

\NewDocumentCommand{\entpot}{o}{\Psi_{\mathrm{ent}}\IfValueTF{#1}{\left(#1\right)}{}}
\NewDocumentCommand{\clspot}{o o}{\Psi_{#1}\IfValueTF{#2}{\left(#2\right)}{}}

\newcommand{\radius}{\mathsf{R}}
\newcommand{\noisesmooth}{\sigma_{\mathrm{sm}}}
\NewDocumentCommand{\scoredps}{m o O{\scoreparam}}{\operatorname{\hat{s}}^{#1}_{#3}\IfValueTF{#2}{(#2)}{}}

\NewDocumentCommand{\transportmap}{m o O{\scoreparam}}{\operatorname{T}_{#1, #3}\IfValueTF{#2}{(#2)}{}}
\NewDocumentCommand{\flowmap}{m m o}{\chi_{#2 | #1}\IfValueTF{#3}{(#3)}{}}
\NewDocumentCommand{\tiltedflowmap}{m m m o}{\chi^{#1}_{#3 | #2}\IfValueTF{#4}{(#4)}{}}
\NewDocumentCommand{\approxtiltedflowmap}{m m m o}{\widetilde{\chi}^{#1}_{#3 | #2}\IfValueTF{#4}{(#4)}{}}

\NewDocumentCommand{\entpredsde}{m m o o O{\param}}{\operatorname{q}^{#1}_{#2}\IfValueTF{#3}{\IfValueTF{#4}{(#4|#3)}{(#3)}}{}}
\NewDocumentCommand{\entpredode}{m m o o O{\param}}{\operatorname{q}^{#1}_{#2}{\IfValueT{#3}{\IfValueTF{#4}{(#4|#3)}{(#3)}}}}
\NewDocumentCommand{\bwdguidedstate}{m m m o o}{\bwdstate_{#3|#2}^{#1}\IfValueT{#4}{\IfValueTF{#5}{\left(#4; #5\right)}{\left(#4\right)}}}
\NewDocumentCommand{\approxbwdguidedstate}{m m o o}{\bwdstate_{\IfValueTF{#3}{#3|#2}{#2}}^{#1, \operatorname{Alg}}\IfValueT{#4}{\left(#4\right)}}

\NewDocumentCommand{\entclfode}{m m o O{\param}}{\mathbf{q}^{#1}[#2]{\IfValueT{#3}{(#3)}}}
\NewDocumentCommand{\entclfsde}{m m o O{\param}}{\mathbf{q}^{#1}[#2]{\IfValueT{#3}{(#3)}}}

\NewDocumentCommand{\rsoppred}{m o}{\operatorname{Q}_\mathcal{RS}\IfValueTF{#1}{\IfValueT{#2}{\left[#1; #2\right]}}{\left[#1\right]}}
\NewDocumentCommand{\rsopclf}{m o}{\mathbf{Q}_\mathcal{RS}\IfValueTF{#1}{\IfValueT{#2}{\left[#1; #2\right]}}{\left[#1\right]}}
\NewDocumentCommand{\simplexproj}{m o}{\pi_{#1}\IfValueT{#2}{(#2)}}
\newcommand{\simplex}[1]{\Delta_{#1}}
\NewDocumentCommand{\bwdsdedrift}{m o}{\eta_{#1}\IfValueT{#2}{\left(#2\right)}}
\NewDocumentCommand{\tiltedbwdsdedrift}{m m o}{\eta^{#1}_{#2}\IfValueT{#3}{\left(#3\right)}}
\NewDocumentCommand{\tiltedclassmass}{m m o O{\noisesmooth}}{\entpredsde{#1}{#4}[#3][#2]}
\NewDocumentCommand{\tiltedcondloglik}{m m o}{m^{#1}_{#2}\IfValueT{#3}{\left(#3\right)}}
\NewDocumentCommand{\tiltedloglik}{m o}{\bar m^{#1}\IfValueT{#2}{\left(#2\right)}}

\usepackage{amsmath,amsfonts,bm}

\def\eqref#1{equation~\ref{#1}}

\def\1{\bm{1}}

\def\eps{{\epsilon}}

\DeclareMathAlphabet{\mathsfit}{\encodingdefault}{\sfdefault}{m}{sl}
\SetMathAlphabet{\mathsfit}{bold}{\encodingdefault}{\sfdefault}{bx}{n}

\DeclareMathOperator*{\argmax}{arg\,max}

\title{Improving Randomized Smoothing Certificates Through Guiding Diffusion-based Denoisers}

\author[1]{Gabriel Victorino Cardoso\footnote{Gabriel Victorino Cardoso is partially funded by the Geolearning chair of Mines Paris -- PSL, funded by Andra, BNP Paribas, CCR and the SCOR Foundation for Science.}}
\author[2]{Sylvain Le Corff\footnote{Sylvain Le Corff is supported by the French government through the France 2030 investment plan, managed by the French National Research Agency,  reference ANR-23-IACL-0007. This work is also partially funded by  the National Research Agency under the France 2030 program, with the reference ANR-25-APEV-0001}}
\author[2]{Rafaël Pinot\footnote{Rafael is partially supported by the French National Research Agency and the French Ministry of Research and Higher Education. This work was also supported by the French government under management of Agence Nationale de la Recherche as part of the ANR JCJC TuLIP, reference ANR-25-CE23-1663.}}

\affil[1]{Center for Statistics and Images, Mines Paris, PSL University, Fontainebleau, France}
\affil[2]{Sorbonne Université, Université Paris Cité, CNRS, Laboratoire de Probabilités, Statistique et Modélisation, LPSM, F-75005 Paris, France}

\date{}

\begin{document}

\maketitle

\begin{abstract}
This paper tackles the problem of improving certified robustness to adversarial examples in image classification. We focus on randomized smoothing, a scalable certification framework that provides provable robustness guarantees by evaluating a classifier under Gaussian perturbations of its input. While increasing the noise level can yield stronger certificates, it also substantially degrades classification accuracy. Recent diffusion-denoised smoothing methods mitigate this trade-off by denoising perturbed inputs before classification, but the denoising process is typically agnostic to the downstream classifier. In this work, we investigate how classifier-informed guidance can be used to steer diffusion denoising toward regions that are more favorable to certification. We introduce an entropy-guided diffusion smoothing method that encourages confident predictions without prescribing a target class.  We further present principled theoretical framework for analyzing our method. This analysis yields sufficient conditions under which increasing the guidance strength improves class separation and, in the binary setting, provably increases the certification radius of diffusion-denoised randomized smoothing.
\end{abstract}
\section{Introduction}
\label{sec:intro}
Modern ML models are vulnerable to adversarial examples, i.e., small (often imperceptible) perturbations of their inputs deliberately crafted to alter their outputs. Since the seminal work of \citep{biggio2013evasion,goodfellow2014explaining}, which first exposed this phenomenon in the context of image classification, a substantial body of work has emerged to study this puzzling problem~\citep{tsipras2018robustness,Meunier2022Consistency,bubeck2023universal,awasthi2023existence,gnecco2025}. More recently, this line of research has extended beyond standard classification settings to large language models, notably through adversarial prompting and jailbreak attacks designed to circumvent model alignment~\citep{carlini2023are,qi2024visual}. Despite extensive efforts, reliably defending ML models against adversarial attacks remains notoriously difficult. One fundamental challenge lies in evaluating a defense: empirical robustness against a particular attack does not guarantee robustness against a stronger, potentially adaptive, adversary. Indeed, many defenses initially thought to be robust were subsequently circumvented under more careful evaluation~\citep{carlini2017adversarial,carlini2019evaluating,tramer2020adaptive}. Since finding the strongest possible attack against a given classifier is generally intractable, an important line of research has instead focused on so-called certified defenses. Rather than assessing robustness against a particular attack, these methods provide formal guarantees that the classifier's prediction remains unchanged under any perturbation whose magnitude is below a given threshold~\citep{lecuyer2018certified,wong2018provable,Tsuzuku2018Lip}.

\textbf{Randomized smoothing.} Among these approaches, randomized smoothing has emerged as a particularly attractive framework for scalable certified robustness~\citep{lecuyer2018certified,Bai2028SecondOrdercertifiedrobustness,cohen2019certified,Yang2020randomizedsmoothingshapes}. Its core idea is rooted in a classical regularization principle saying that convolving a potentially irregular function with a Gaussian measure produces a smoother function whose sensitivity to input perturbations can be controlled. In the classification setting, randomized smoothing applies this principle by computing the probability distribution of a base classifier's predictions under Gaussian perturbations of its input. The resulting mapping (from inputs to distributions over predictions) defines a smoothed classifier whose variation under input perturbations can be explicitly controlled. In particular, if the probability of the most likely prediction is sufficiently separated from that of its strongest competitor, perturbations up to a certain magnitude cannot reverse their ordering. This magnitude can be characterized explicitly in terms of these two probabilities, yielding a certified $\ell_2$ radius within which the most likely prediction of the smoothed classifier is guaranteed to remain unchanged.

\textbf{Improving randomized smoothing with diffusion models.} While randomized smoothing provides an appealing route toward scalable certified robustness, its main limitation follows directly from its smoothing mechanism. Increasing the standard deviation of the Gaussian noise generally allows for larger certified radii, but also produces increasingly corrupted inputs on which the underlying classifier becomes less accurate. An important line of research has consequently sought to alleviate this trade-off between classification accuracy and certified robustness~\citep{salman2019provably,jeong2021smoothmix,jeong2023confidenceaware}. Recently, diffusion models have emerged as a promising tool for addressing this limitation. Diffusion-denoised smoothing first applies the Gaussian perturbation required by randomized smoothing and subsequently uses a pretrained diffusion model to denoise the corrupted input before classification~\citep{carlini2023certified,jeong2023multiscale,shpilevskiy2025adaptivediffusiondenoisedsmoothing}. The core idea of this concept is that the inverse process of a diffusion model can map a perturbed observation $X_{\noisesmooth}$ (with noise level
$\noisesmooth$) back into the unperturbed data distribution. Essentially, instead of trying to classify the noisy sample, the idea is to perform classification on a surrogate sample drawn from the denoised posterior distribution $\mu_z$, i.e., the conditional distribution of the denoised sample given $X_{\noisesmooth}=z$. This allows to recover some of the classification accuracy lost when injecting noise for randomized smoothing while leaving the certification framework intact. Existing approaches, however, typically rely on an unguided diffusion process whose objective is simply to bring the corrupted input back toward the data distribution, i.e., have $\mu_z$ as close as possible from it. While this can considerably improve classification accuracy, it does not fully exploit the flexibility offered by the diffusion process. For certified classification, recovering a plausible sample is not the only objective: ideally, the denoising trajectory should also favor regions of the data distribution where the downstream classifier makes confident and stable predictions, thereby increasing the likelihood of obtaining a strong certificate. 
%

\textbf{Contributions.} In this paper, instead of sampling $\mu_z$, we propose to sample a law that concentrates on unambiguous reconstructions, but still guaranties that no label supported by the
observation is excluded a priori. This motivates the introduction of a tilted target distribution $\mu_z^{\pot}\propto \rme^{\pot}\mu_z$, where $\pot$ is a bounded potential used to concentrate  the original target with respect to confident regions. This naturally suggests using information from the classifier itself to define $\pot$ and guide the denoising process toward samples that are not only plausible, but also favorable for certification.\footnote{Concurrent work~\cite{shpilevskiy2025adaptivediffusiondenoisedsmoothing} also considers guided denoising, but uses the observed input itself to steer the reconstruction in order to improve predictive accuracy. In contrast, our guidance is derived from the downstream classifier and explicitly aims to favor regions that are favorable for certification.} Sampling the tilted  target is arguably challenging as $\mu_z$ is only accessible through the backward
dynamics, and the normalizing constant of $\mu_z^{\pot}$ is intractable. However, we note that tilting the endpoint of the backward process is equivalent to updating the score network and perturbing the drift of the diffusion. Hence we address this issue by using a guidance scheme inspired by 
\citep{chung2023diffusion,wu2023practical,cardoso2024monte}.  Our contributions can be summarized as follows.
\begin{itemize}[leftmargin=20pt]
\item[\textbf{C1}] We introduce entropy-guided randomized smoothing, which couples the downstream classifier with a projection step of the perturbed point $x$ into zones that are {\it both} likely according to 
the data distribution {\it and} represents region of low-entropy for the downstream classifier.
\item[\textbf{C2}] Under reasonable assumptions on the data distribution and on the potential being used, we prove that the probability of the
most likely prediction is nondecreasing in the guidance parameter. In the binary setting, we establish a stronger monotonicity result showing that the diffusion-denoised randomized-smoothing certified radius obtained via guided diffusion is also nondecreasing in the guidance parameter, hence demonstrating that guidance provably improves the certificate obtain with diffusion-denoised smoothing.
\item[\textbf{C3}] We evaluate numerically in several settings the proposed method. In a controlled setting we show that the proposed projection into low-entropy regions do achieve bigger separation between modes and avoid zones of transition between models. We also show that this gain of certified accuracy for a given radius translate to image datasets, even though it implies a bigger memory footprint which might be limiting for high-dimensional / complex classifier problems.
\end{itemize}
\textbf{Paper organization.} The remainder of the paper is organized as follows. Section~\ref{sec:background} reviews the necessary background on randomized smoothing and diffusion-based denoising. Section~\ref{sec:guidedifdensmooth} introduces classifier-guided diffusion smoothing and our entropy-based guidance mechanism. Section~\ref{sec:mainresults} develops the theoretical foundations of our approach, characterizing the effect of guidance on class probabilities and establishing conditions under which it improves certified robustness. Finally, Section~\ref{sec:numerical} presents our empirical evaluation, and Section~\ref{sec:conlusion} concludes the paper with discussions and perspectives. All proofs are postponed to appendix~\ref{sec:technical}.
\section{Notations and background}
\label{sec:background} Let us consider a classification task with input space $\rset^d$ (encoding a set of images) and
output space $\discrspace=\{1,\dots,K\}$. We denote by $\pdata$ the  ground-truth data distribution on $\rset^d$ and write $\simplex{K}$ for the probability simplex over $\discrspace$. For this problem, we define a soft classifier as a mapping $\pred:\rset^d\to\simplex{K}$. This mapping induces
a hard classification rule defined as follows:
\begin{equation}
\clf(x)\eqdef\argmax_{y\in\discrspace}\pred(y\mid x).
\label{eq:hardclassifier}
\end{equation}
Because randomized smoothing and diffusion-denoised smoothing are classifier-agnostic certification strategies, we assume throughout the paper a fixed classifier $\pred:\rset^d\to\simplex{K}$. The decision regions associated with this classifier are given, for all $y\in\discrspace$, by $\classregion{y}[\operatorname{q}]\eqdef\{x\in\rset^d:\ \clf(x)=y\}.$ 
Accordingly, the robustness of $\clf$ at $x$ is measured by the largest
Euclidean ball around $x$ on which the prediction is constant, i.e.,
\begin{equation}
\label{eq:exact-radius}
    \certR{\clf}{x} \eqdef \sup\{\tau \in \rsetpos \mid \ball{x}{\tau} \subset \classregion{\clf[x]}[\operatorname{q}]\}\eqsp.
\end{equation}
In most settings, $\certR{\clf}{x}$ is not available explicitly, and
the objective of certification is to introduce classifiers for which a nontrivial lower bound for (\ref{eq:exact-radius}) can be computed with high confidence.
\subsection{Standard Randomized smoothing}
\label{sec:randomized-smoothing}
Randomized smoothing transforms any base classifier into a smoothed classifier whose certified radius can be estimated with arbitrarily high confidence using Monte Carlo sampling. For a given noise level $\noisesmooth>0$, the randomized smoothing operator over the space of predictive distributions $\simplex{K}^{\rset^d}$ is defined as the mapping $\rsoppred{\noisesmooth}$ that for any soft classifier $\operatorname{q} \in \simplex{K}^{\rset^d}$ produces a smooth soft classifier $\rsoppred{\noisesmooth}[\operatorname{q}] \in \simplex{K}^{\rset^d} $ defined as follows
\begin{equation}
\label{eq:randomized_smoothing:operator}
        \rsoppred{\noisesmooth}[\operatorname{q}](y\mid x) \eqdef \PE{}{ \pred(y\mid Z_x) }, \quad \text{ with } {Z_x \sim \gaussiand{x}{\noisesmooth^2\Id_d}}.
\end{equation} 
We can then directly define the associated randomized-smoothed hard classifier as $\rsopclf{\noisesmooth}[q]$ by analogy with~(\ref{eq:hardclassifier}). 
For a given input $x$, let $c_A$ and $c_B$ denote respectively the most likely and second most likely classes under the smoothed prediction distribution:
\begin{equation*}
c_A \eqdef \argmax_{y \in \discrspace} \rsoppred{\noisesmooth}[\pred](y \mid x),
\qquad
c_B \eqdef \argmax_{y \in \discrspace \setminus \{c_A\}} \rsoppred{\noisesmooth}[\pred](y \mid x).
\end{equation*}
Using these notations, previous work~\citep{salman2019provably,Zhai2020MACER,sukeni2022IntriguingRandomizedSmoothing} have shown that the gap between the probabilities assigned to these two classes determines a certified $\ell_2$ neighborhood around $x$ within which the prediction of the smoothed classifier cannot change. Specifically, they show that 
\begin{equation*}
\label{eq:cohen-radius}
\certR{\rsopclf{\noisesmooth}[q]}{x} \geq 
\frac{\noisesmooth}{2} \left[\inverrf[\rsoppred{\noisesmooth}[\pred](c_A \mid x)]-\inverrf[\rsoppred{\noisesmooth}[\pred](c_B\mid x)]\right],
\end{equation*}
where $\inverrf$ is the inverse cumulative distribution function of the standard Gaussian distribution.
Importantly, this result does not require any particular property on the base model $\pred$. Designing a certifiably robust classifier therefore reduces to designing a base classifier whose smoothed predictions exhibits a sufficiently large margin for a given noise level $\noisesmooth$. In general, however, the smoothed soft classifier $\rsoppred{\noisesmooth}[\pred]$ cannot be evaluated exactly, since its computation involve an expectation over Gaussian perturbations. Instead, a Monte Carlo procedure is used that either returns an estimate of $\rsopclf{\noisesmooth}[\pred](x)$ or abstains when there is insufficient statistical evidence to identify the most likely prediction. The classical sampling and prediction procedures under Gaussian noise are given in Algorithms~\ref{alg:sample-guided} and~\ref{alg:predict-guided} (Appendix~\ref{sec:algo}). In particular, Algorithm~\ref{alg:predict-guided} identifies the two most frequently observed classes, with respective counts $n_A$ and $n_B$, and returns the empirical majority class only when their frequencies are statistically distinguishable. This is assessed using $\Call{BinomPValue}{n_A,n_A+n_B,1/2}$, the two-sided binomial-test $p$-value for the null hypothesis that the two classes have equal probability; otherwise, the procedure abstains.
\subsection{Score-based generative models}
\label{sec:sbgm}
Score-based generative modeling uses stochastic differential equations (SDEs) \citep{ song2021score,lim2023score} to transform data into noise and then generate new samples by reversing the noising process.
Due to the proximity with the randomized smoothing setting, we focus the presentation on the variance exploding framework and refer the readers to \citep{song2021score} for the general presentation. We consider a time horizon $T \in \rsetpos$ and a smooth increasing noising function $\noisefn : [0, T] \rightarrow [0, T]$.
The forward diffusion process is defined for all $t\geq 0$ by 
\begin{equation}
\label{eq:forward-SDE:beta}
    \fwdstate_t = X_0 + \int_{0}^{t}\diffusion[t]\, \dbrown{t},
\end{equation}
where $X_0 \sim \pdata$ and $(\brownvar{t})_{t\geq 0}$ is a standard Brownian motion on $\rset^d$ and $\diffusion[t] = (2 \noisefn[t]\dnoisefn[t])^{1/2}$.
By elementary properties of Brownian motion, $\int_{0}^{t} g(t) \dbrown{t} \sim \gaussiand{0}{\noisefn[t]^2 \idm}$ and thus
if we denote by $\fwdmarg{t}$ the density of $\fwdstate_t$ we have that
\begin{equation}
    \label{eq:forward-SDE:marginal}
    \fwdmarg{t}[x] = \int \gaussiand{x_0}{\noisefn[t]^2 \Id}[x] \pdata[\rmd x_0] \eqdef \pdata * \gaussiand{0}{\noisefn[t]^2 \idm} \eqsp,
\end{equation}
where $\noisefn[t]^2 = \int_0^{t} \diffusion[t]^2 \rmd s$ and $\gaussiand{m}{\Sigma}[\cdot]$ is the p.d.f. of a Gaussian distribution with mean $m$ and covariance matrix $\Sigma$. 
The time-reversal of \eqref{eq:forward-SDE:beta} is formally given by the solution of the equation
\begin{equation}
    \label{eq:bwd_sde}
    \bwdstate_t = \bwdstate_0 + \int_{0}^{t} \bwddiffusion[s]^2\nabla \log \fwdmarg{T-s}[\bwdstate_{s}]\rmd s+ \int_{0}^t \bwddiffusion[s]\,\daltbrown{s},
\end{equation}
where $\bwddiffusion[t]=\diffusion[T-t]$.
For each $(s, t) \in [0, T]^{2}$ with $s < t$ we define $\bwdkern{s}{t}$ to be a regular conditional distribution of $\bwdstate_{t}$ given $\bwdstate_{s}$. The score $\nabla\log \fwdmarg{t}$ is unknown but can be approximated through the learning of a multi-level Gaussian denoiser for $\pdata$. 
Indeed, by differentiating \eqref{eq:forward-SDE:marginal}, we obtain Tweedie's formula
\begin{equation}
    \label{eq:tweedies_formula}
    \CPE{}{\fwdstate_t}{\fwdstate_0} = \fwdstate_t + \noisefn[t]^2\nabla \log \fwdmarg{t}[\fwdstate_t] \eqsp.
\end{equation}
As the conditional expectation is the minimizer of the MSE for $\operatorname{L}_2$ variables, 
\eqref{eq:tweedies_formula} shows that estimating the score $\nabla \log \fwdmarg{t}$ is equivalent to estimating a denoising network $\denoisernet
: \rset^d \times [0, \noisefn[T]] \to \rset^d$
that minimizes
${\PE{}{\normp{\denoisernet[\state_0 + \noisefn[t] Z, \noisefn[t]] - \state_0}[2]^2}}$
where $Z \sim \gaussiand{0}{\Id_d}$.
As the score must be learned for all times $t \in [0, T]$, one usually minimizes
\begin{equation}
\label{eq:denoising_matching_objective}
    \mathcal{L}_{\mathrm{denoiser}}(\theta)= \int_{0}^{\noisefn[t]} \eta(\varsigma) {\PE{}{\normp{\denoisernet[\state_0 + \varsigma Z, \varsigma] - \state_0}[2]^2}} \rmd \varsigma\eqsp,
\end{equation} and $\eta: [0, \noisefn[t]] \rightarrow \rsetpos$ is a weighting function. We refer the readers to \cite{karras2022elucidating} for further details on the choice of $\eta$ and parameterization of the denoiser network. The denoiser $\denoisernet$ can then be converted to a score approximation by \eqref{eq:tweedies_formula} which leads to
$\scorenet[x] = \left(\denoisernet[x, \noisefn[t]] - x\right)/{\noisefn[t]^2}$.

Score-based models have been extensively studied from a theoretical perspective. The error between $\pdata$ and the approximated distribution  is commonly decomposed into  (i) mixing error, (ii) discretization error, and (iii) approximation error. Existing works establish sampling guarantees for instance for classical noising process
\citep{chen2023sampling, chen2023improved, benton2024nearly, conforti_kl, strasman2025an, strasman2026forgetting} and for Critically Damped Langevin Diffusions  \citep{chen2023sampling, conforti_kl, strasman2026wasserstein}. 

\textbf{The backward equation and randomized smoothing.}
The backward equation can be seen as a projection of a noisy sample $z$ back into the data distribution.
Indeed, given a single
noisy observation $z$ at level $\noisesmooth$, one might integrate \eqref{eq:bwd_sde} from
$T-t(\noisesmooth)$ to $T$, where $t(\noisesmooth)$ is such that $\noisefn[t(\noisesmooth)] = \noisesmooth$. This produces a sample from the denoised posterior
\begin{equation}
\label{eq:denoised-post}
    \mu_z \eqdef\law{X_0 \mid \overrightarrow{X}_{\noisesmooth}=z} = \law{\bwdstate_{T} |\bwdstate_{T-t(\noisesmooth)}=z} = \bwdkern{T-t(\noisesmooth)}{T}[z][\cdot].
\end{equation}
The distribution $\mu_z$ is the law that the (unguided) denoised samples. 
\section{Guided diffusion-denoised smoothing}
\label{sec:guidedifdensmooth}
Diffusion-denoised smoothing uses a diffusion model to map the noisy observation produced by randomized smoothing back toward the data distribution before classification. More formally, as introduced by~\citet{carlini2023certified}, it constructs the mapping $z \mapsto \PE{}{\clf(U_z)}$, with $U_z\sim\mu_z$. Its effectiveness therefore depends on how much mass $\mu_z$ assigns to regions where the downstream classifier $\clf$ is both accurate and confident. However, since $\mu_z$ is $\clf$-agnostic, there is no reason for it to concentrate its mass on such regions. Our approach builds on this observation. Rather than sampling directly from $\mu_z$, we seek to bias the denoising process toward regions where $\clf$ makes confident predictions (while retaining the information contained in the noisy observation). To this end, we introduce a guided diffusion method where the unconditional denoising is adapted at sampling time using external guidance. The goal of guidance is to provide a flexible framework for steering diffusion processes toward a prescribed target distribution. 

\textbf{Guided diffusion-denoising.} 
Let $\pot:\rset^d\to\rset$ be a smooth function, referred to as the {\it tilting potential}, we define the tilted data distribution by 
\begin{equation*}
    \tiltedpdata{\pot}[x] \eqdef \nofrac{\exp(\pot[x]) \pdata[x]}{  \int \exp(\pot[\tilde{x}]) \pdata[\tilde{x}] \rmd \tilde{x}} \eqsp. 
\end{equation*}
The guided reverse diffusion is simply given by \eqref{eq:bwd_sde} with $\nabla\log \fwdmarg{t}$
replaced by $\nabla\log \tiltedfwdmarg{\pot}{t}$ where, for every $t > 0$ and every $z\in\rset^d$, we have 
\begin{equation}
\label{eq:tilted:score}
\nabla\log \tiltedfwdmarg{\pot}{t}[z]=\nabla\log \fwdmarg{t}[z]+\doobh{t}[z]\eqsp, \text{and  }G_t(z)\eqdef\CPE{}{\fwdstate_t=z}{\rme^{\pot[X_0]}}. 
\end{equation}
The guided reverse diffusion started at $\bwdstate_{\noisesmooth}=z$ has terminal law defined as $\mu_z^{\pot}(\rmd u)\propto \rme^{\pot(u)}\mu_z(\rmd u)$. The target of the guided
sampler is not the tilted data distribution $\pdata^{\pot}$ but $\mu^{\pot}_z$. In fact, the algorithm guides the
 reconstructions of $z$ to preserve prior information carried by the noisy sample. The ideal guidance term is the Doob $h$-transform $\doobh{t}[z]$, which is often untractable and approximated in practice. 
We define $\tiltedbwdsdedrift{\pot}{t}$, and $\tiltedbwdkern{\pot}{s}{t}$ analogously to $\bwdsdedrift{t}$, and $\bwdkern{s}{t}$ using the tilted score $\nabla \log \tiltedfwdmarg{\pot}{t}$ instead of $\nabla \log \fwdmarg{t}$. 
Then, the backward guided diffusion is solution to
\begin{equation*}
    \bwdguidedstate{\pot}{T-t}{T}[z]
    = z + \int_{T-t}^{T} \bwddiffusion[s]^2 \nabla \log \tiltedfwdmarg{\pot}{T-s}[\bwdguidedstate{\pot}{T-t}{s}[ z]]\rmd s
     +\int_{T-t}^{T}  \bwddiffusion[s]\,\daltbrown{s} \eqsp.
\end{equation*}
For a given smoothing level $\noisesmooth$ and potential $\pot$,
analogously to diffusion-denoised randomized smoothing, our scheme constructs the mapping $z \mapsto \PE{}{\clf(U_z^{\pot})}$, with $U_z^{\pot} \sim \mu^{\pot}_z$. More formally, we define the soft classifier $\tiltedclassmass{\pot}[]{}$ such that for any $y \in \discrspace$ and $z \in \rset^d$ we have 
\begin{equation}
\label{eq:tiltedclassifier}
    \tiltedclassmass{\pot}{y}[z]=\PE{}{\indi{\classregion{y}[\pred]}[\bwdguidedstate{\pot}{T-t(\noisesmooth)}{T}[z]]}\eqsp.
\end{equation}
This soft classifier then serves as the base classifier to which we apply randomized smoothing, as defined in~\eqref{eq:randomized_smoothing:operator}. When $\pot \equiv 0$, the mapping $\tiltedclassmass{\pot}[]{}$ reduces to the standard diffusion-denoised classifier introduced by~\cite{carlini2023certified}. This naturally raises the question of whether a non-trivial tilting potential can yield a base classifier more favorable to randomized smoothing than $\tiltedclassmass{0}[]{}$.

\textbf{Choice of the tilting potential.} 
It would be natural to aim for a high-confidence prediction for the base (non-perturbed) input $x$. Unfortunately, we are not allowed to access this input without compromising the guarantees provided by random smoothing. Consequently, we must select a tilting potential that directs the denoising toward a classification region with high confidence without accessing the input $x$. A logical objective in this context is therefore to target a potential $\pot$ designed to generate classifier predictions with low entropy (regardless of the prediction being made). A natural choice for such a potential is $\pot = \lambda \entpot$ with 
\begin{equation}
\label{eq:entropy-potential}
\entpot[z] \eqdef - \ShEnt[\pred[z]]=\sum_{k=1}^K\pred[z][k]\log \pred[z][k], \text{ and } \lambda \geq 0. 
\end{equation}
Since $\entpot$ is larger when the entropy is smaller, adding its gradient to the reverse dynamics encourages samples to move toward regions where the classifier is confident. 
%
%
%
\section{Improved certificate for guided diffusion-denoised smoothing}
\label{sec:mainresults}
In this section, we study the effect of the guidance parameter $\lambda$ on the certificate obtained with diffusion-denoised randomized smoothing. As recalled in Section~\ref{sec:background}, the certified radius depends on the separation between the largest class probabilities of the smoothed classifier. We therefore analyze how these probabilities evolve with $\lambda$. We first characterize the effect of guidance on the class probabilities after denoising, and then study their behavior after averaging over the Gaussian perturbation. This yields sufficient conditions under which guidance increases the probability margin between the most likely class and any other of the classes. Finally, in the binary setting, we show that this implies that the certified radius is nondecreasing with $\lambda$ hence demonstrating that our scheme improves the certified radius provided by diffusion-denoised randomized smoothing.  Throughout we consider a reference fixed prediction model $\pred$ and $\pot = \lambda \entpot$ with $\lambda \geq 0$. For any $x \in \rset^d$ and $y \in \discrspace$, we defined the probabilities associated to the guided diffusion-denoised randomized smoothing as 
\begin{equation}
\label{eq:def:guided-proba}
p_y^\lambda(x)\eqdef  \rsoppred{\noisesmooth}[\tiltedclassmass{\lambda\entpot}[]{}](y\mid x) = \PE{}{\tiltedclassmass{\lambda\entpot}{y}[Z_x]}, \eqsp \text{ where } Z_x \sim\gaussiand{x}{\noisesmooth^2\Id_d}.
\end{equation}
We start our analysis at the level of a single noisy observation $z$. Intuitively , increasing $\lambda$ tilts the denoised posterior toward samples with larger values for $\entpot$
, and hence toward regions where the downstream classifier has lower entropy. This does not, however, imply that the probability of every class increases. In fact, guidance redistributes probability mass among the classifier's decision regions. The following lemma characterizes this redistribution more precisely. Specifically, it establishes that for a fixed noisy observation $z$, the probability assigned by $\tiltedclassmass{\pot}[]{}$ to a class $y$ increases with $\lambda$ when an expected weighted average value of the potential within class $y$ is greater than its average under the denoising distribution. 
\begin{lemma}
\label{lem:tilting-derivative-integrated}
Let $z \in \rset^d$ and  $y\in\discrspace$ such that $\tiltedclassmass{\pot}{y}[z] > 0$ we define the expected weighted average value of the potential within class $y$ and its average under the denoising distribution respectively as $\tiltedcondloglik{\pot}{y}[z]\eqdef\CPE{}{\bwdguidedstate{\pot}{T-t(\noisesmooth)}{T}[z] \in \classregion{y}[\pred]}{\pot[\bwdguidedstate{\pot}{T-t(\noisesmooth)}{T}[z]]}$ and $\tiltedloglik{\pot}[z]=\PE{}{\pot[\bwdguidedstate{\pot}{T-t(\noisesmooth)}{T}[z]]}$. Assume that $z$ is such that for all $\lambda \geq 0$, we have $Z_\lambda(z) \eqdef \bwdkern{T-t(\noisesmooth)}{T} \exp(\lambda \entpot)(\scalefn{t(\noisesmooth)}z) < \infty $. 
Then, 
$$
\partial_\lambda \tiltedclassmass{\lambda \entpot}{y}[z]=\tiltedclassmass{\lambda \entpot}{y}[z]\left(\tiltedcondloglik{\lambda \entpot}{y}[z]-\tiltedloglik{\lambda \entpot}[z]\right).
$$
Moreover, for all classes $y,y' \in \discrspace$,
$$
\partial_\lambda\log\frac{\tiltedclassmass{\lambda \entpot}{y}[z]}{\tiltedclassmass{\lambda \entpot}{y'}[z]}=\tiltedcondloglik{\lambda \entpot}{y}[z]-\tiltedcondloglik{\lambda \entpot}{y'}[z].
$$
\end{lemma}
%
%
Lemma~\ref{lem:tilting-derivative-integrated} characterizes how guidance modifies the output of $\tiltedclassmass{\lambda \entpot}{}$ for a fixed noisy observation $z$. Certification, however, depends on the probabilities $p_y^\lambda(x)$ obtained after averaging over the random variable $Z_x$. Averaging the identity of Lemma~\ref{lem:tilting-derivative-integrated} yields $\PE{}{\tiltedclassmass{\lambda \entpot}{y}[Z_x] \left( \tiltedcondloglik{\lambda \entpot}{y}[Z_x] - \tiltedloglik{\lambda \entpot}[Z_x] \right)}.$ Thus, to study whether guidance increases the separation between the reference class $c_A$, defined as the most likely class at $\lambda=0$, and its competitors, it is sufficient to compare their rates of change with respect to $\lambda$. This motivates the following assumption.
\begin{assumption}
\label{ass:gap-dominance}
Let $x \in \rset^d$, $Z_x\sim\gaussiand{x}{\noisesmooth^2\Id_d}$ and use the notations of Lemma~\ref{lem:tilting-derivative-integrated}. For every $\lambda\geq 0$ and every $y\in\discrspace$, define
$$
\Gamma_y^\lambda(x)\eqdef\PE{}{\tiltedclassmass{\lambda \entpot}{y}[Z_x]\left(\tiltedcondloglik{\lambda \entpot}{y}[Z_x]-\tiltedloglik{\lambda \entpot}[Z_x]\right)} \quad \text{ and } c_A:= \argmax_{y\in\discrspace} p_y^0(x).
$$
Then, for every $\lambda\geq 0$ and every $y\neq c_A$, we have $\Gamma_{c_A}^\lambda(x)\geq \Gamma_y^\lambda(x)$. 
\end{assumption}
%
%
%
Assumption~\ref{ass:gap-dominance} requires the probability of the reference class $c_A$ to vary with $\lambda$ at least as favorably as that of any competing class. Equivalently, it requires the derivative of each pairwise margin $p_{c_A}^\lambda(x) - p_y^\lambda(x)$ to be nonnegative. The following proposition shows that this condition is sufficient to preserve the reference class while ensuring that its probability margin over every competitor is nondecreasing.
\begin{proposition}
\label{prop:preservation-majority-gamma}
Let $x \in \rset^d$ and assume that $c_A =\argmax_{y\in\discrspace} p_y^0(x)$
is unique and that Assumption~\ref{ass:gap-dominance} holds. Then, for all
$\lambda\geq 0$ and all $y\neq c_A$, we have $$p_{c_A}^\lambda(x) \geq p_y^\lambda(x) \quad \text{ and }
p_{c_A}^\lambda(x)-p_y^\lambda(x) \geq p_{c_A}^0(x)-p_y^0(x)>0.
$$
\end{proposition}
Proposition~\ref{prop:preservation-majority-gamma} shows that, under Assumption~\ref{ass:gap-dominance}, increasing the guidance strength improves the probability margin between the reference class $c_A$ and every competitor. We now specialize to binary classification, where the two class probabilities sum to one. In this setting, the previous result can be strengthened to show that increasing the guidance strength directly improves the certified radius.
%
%
%
%
%
\begin{proposition}
\label{prop:radius-monotonicity-certified-margin}
Assume $\vert \discrspace \vert = 2$ and that Assumption~\ref{ass:gap-dominance} holds. Let $x \in \rset^d$ and assume that $c_A =\argmax_{y\in\discrspace} p_y^0(x)$
is unique. Denote by $c_B$ the remaining class in $\discrspace$ after removing $c_A$. Then, the mapping
$$
\lambda\mapsto \frac{\noisesmooth}{2}\left[\inverrf[\rsoppred{\noisesmooth}[\entpredsde{\lambda\entpot}{\noisesmooth}](c_A \mid x)]-\inverrf[\rsoppred{\noisesmooth}[\entpredsde{\lambda\entpot}{\noisesmooth}](c_B\mid x)]\right]
$$
is nondecreasing. In other words, increasing $\lambda$ improves the certified radius for $\entpredsde{\lambda\entpot}{\noisesmooth}$
\end{proposition}
%
%
Overall, our analysis provides sufficient conditions under which classifier-informed guidance leads to more favorable class probabilities for randomized smoothing, with a direct guarantee on the certified radius in the binary setting. We next investigate empirically how these effects manifest in practice.
\section{Numerical experiments}
\label{sec:numerical}
As previously mentioned, the quantity $\doobh{t}[z]$ from \eqref{eq:tilted:score} is often untractable if $\pdata$ is not known analytically. This guidance can, however, be implemented in several ways, from straightforward approximation such as in \cite{chung2023diffusion,song2023pseudoinverseguided}, or using asymptotically correct samplers based on Sequential Monte Carlo (SMC) methods \citep{wu2023practical,cardoso2024monte,nazemi2024particlefilteringbasedlatentdiffusioninverse}, or Sequential Langevin Monte Carlo \cite{zhang2025improving}. Here we focus on the solution provided in \citep{chung2023diffusion}, where given an approximation $\scorenet[z, t]$ of $\nabla \log \fwdmarg{t}$, the authors propose using
\begin{equation}
    \label{eq:dps_score}
    \scoredps{\pot}[z, t] \eqdef \scorenet[z, t] + \zeta \nabla_z \pot[z + \noisefn[t]^2\scorenet[z, t]] \eqsp,
\end{equation}
with $\zeta > 0$ an hyperparameter, as an approximation of \eqref{eq:tilted:score}. The overall score is thus tractable using an automatic differentiation tensor library.
We will refer to this approximation as \dps. Furthermore, exact integration of \eqref{eq:bwd_sde} are also out of reach,
and thus one often employ a given discretization in order to have a tractable simulation algorithm. We use the {\ddpm}(\cite{ho2020denoising}) discretization.
Given $z \in \rset^d$, $k \in \nset$, $t_0 \leq \cdots \leq t_k$ (usually with $\noisefn[t_k] = \noisesmooth$), we define $\approxbwdguidedstate{\pot}{0}(z) = z \eqsp$ and for $\ell=0, \cdots, k-1$, 
\begin{equation}
    \label{eq:ddpm_dps_chain}
    \approxbwdguidedstate{\pot}{\ell+1}(z) = \approxbwdguidedstate{\pot}{\ell}(z) +  \noisefn[t_{k-(\ell+1)}]^2 \scoredps{\pot}[\approxbwdguidedstate{\pot}{\ell}(z), t_{k-\ell}] + \frac{\noisefn[t_{k-(\ell+1)}]}{\noisefn[t_{k-\ell}]}(\noisefn[t_{k-\ell}]^2 - \noisefn[t_{k-(\ell+1)}]^2)^{1/2}Z_{\ell+1} \eqsp,
\end{equation}
where $(Z_\ell)_{\ell \in \{1, \cdots, k\}}$ is a sequence of mutually independent standard Gaussian variables. As the $\approxbwdguidedstate{\pot}{k}(z)$ is an approximate version of $\bwdguidedstate{\pot}{T-t_k}{T}[z]$, we will also write it as $\approxbwdguidedstate{\pot}{T-t_k}[T](z)$, but one should always remember that there is implicitly a discretization of the interval $[T-t_k, T]$.

\newcommand{\scattergmm}[2]{
    \begin{tikzpicture}
        \begin{axis}[
            width=#2,
            height=#2,
            domain=1:1,
            enlargelimits=false,
            ticks=none,
            xmin=-1.5, xmax=1.5,
            ymin=-1.5, ymax=1.5,
            ]
            \addplot+ [
                scatter,
                mark=|,
                only marks,
                point meta={\thisrow{class}},
                point meta min=0,
                point meta max=11,
                mark size=0.5pt,
                ]table [col sep=comma]{plots/gmm/#1};
        \end{axis}
    \end{tikzpicture}
}
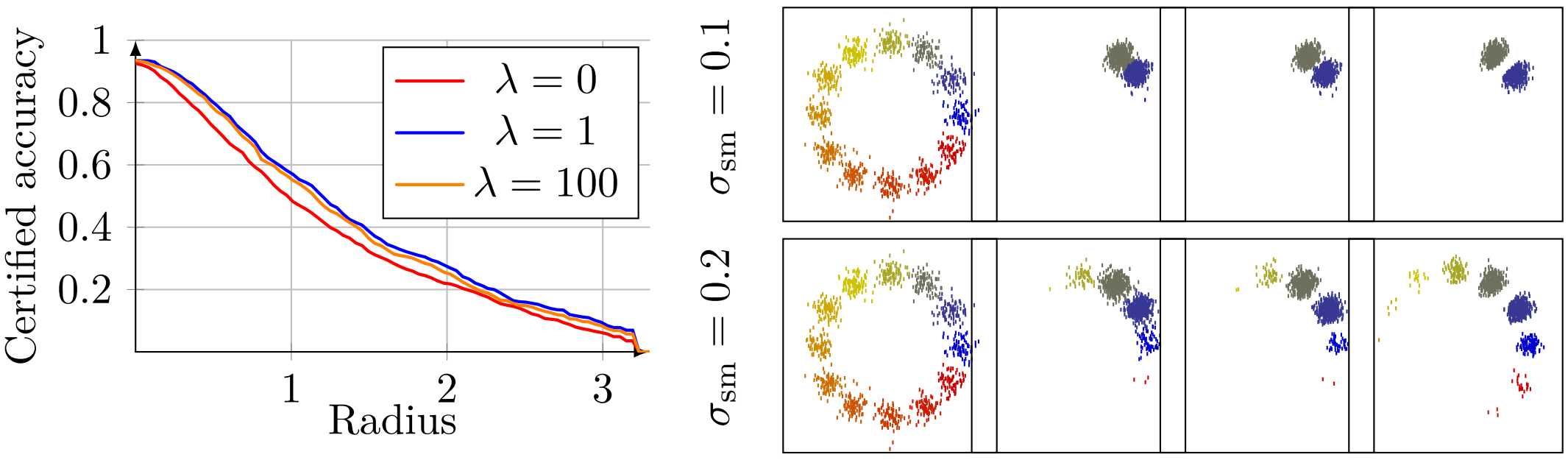
\begin{figure}[!ht]
    \centering
    \subfloat{
        \begin{tabular}{c} 
        \begin{tikzpicture}[line cap=round]
        \begin{axis}[
            domain=1:1,samples=80,
            xmin=0, xmax=3.3,
            ymin=0, ymax=1,
            x=1.4cm, y=2.8cm,
            axis lines=middle,
                axis line style={->},
                x label style={at={(axis description cs:0.5,-0.12)},anchor=north},
                y label style={at={(axis description cs:-0.15,.5)},rotate=90,anchor=south},
            grid=both,
            ylabel=Certified accuracy,
            xlabel=Radius,
            ]
            \addplot[thick,red] table [x=tau, y=certified_accuracy, col sep=comma]{plots/cifar10/certified_accuracy_l2radius/Certified_.csv};
            \addlegendentry{$\lambda=0$}
            \addplot[thick,blue] table [x=tau, y=certified_accuracy, col sep=comma]{plots/cifar10/certified_accuracy_l2radius/DPS_1.csv};
            \addlegendentry{$\lambda=1$}
            \addplot[thick,orange] table [x=tau, y=certified_accuracy, col sep=comma]{plots/cifar10/certified_accuracy_l2radius/DPS_100.csv};
            \addlegendentry{$\lambda=100$}
        \end{axis}
        \end{tikzpicture}
        \\
        \end{tabular}
    }%
    \subfloat{%
        {\begin{tabular}{
            >{\centering\arraybackslash} m{.02\textwidth} 
            >{\centering\arraybackslash} m{.08\textwidth} 
            >{\centering\arraybackslash} m{.08\textwidth} 
            >{\centering\arraybackslash} m{.08\textwidth} 
            >{\centering\arraybackslash} m{.08\textwidth}
            }
                \rot{\hspace{-16pt}$\noisesmooth=0.1$}
                &%
                {\scattergmm{samples_per_class.csv}{.22\textwidth}}
                &%
                {\scattergmm{samples_per_class_sigma_0.1_alg_DPS_0.csv}{.22\textwidth}}
                &%
                {\scattergmm{samples_per_class_sigma_0.1_alg_DPS_1.csv}{.22\textwidth}}
                &%
                {\scattergmm{samples_per_class_sigma_0.1_alg_DPS_10.csv}{.22\textwidth}}
                \\
                \rot{\hspace{-16pt}$\noisesmooth=0.2$}
                    &%
                    {\scattergmm{samples_per_class.csv}{.22\textwidth}}
                &%
                {\scattergmm{samples_per_class_sigma_0.2_alg_DPS_0.csv}{.22\textwidth}}
                &%
                {\scattergmm{samples_per_class_sigma_0.2_alg_DPS_1.csv}{.22\textwidth}}
                &%
                {\scattergmm{samples_per_class_sigma_0.2_alg_DPS_10.csv}{.22\textwidth}}
        \end{tabular}}
    }
    \caption{On the left, certified accuracy over several $\noisesmooth$ on the CIFAR-10 dataset using $\pot = \lambda \entpot$. On the right, illustration of the Gaussian mixture toy problem (first subplot) and of the proposed method with $\pot=\lambda \entpot$ and values $\lambda = 0, 1, 10$ respectively.}
    \label{fig:toy+CIFAR}
\end{figure}

\textbf{Toy example.} We first consider a toy-example where $\pdata$ is a mixture of twelve two-dimensional Gaussian distributions with variance $10^{-2}$ and whose means $\{\mu_i\}_{i=1}^{12}$ are arranged in an equidistant fashion in the unitary circle.
We then consider the { \it Bayes} classifier for this mixture, namely, the classifier defined by
$
    \pred[x][y] \eqdef \nofrac{\gaussiand{\mu_y}{10^{-2}\operatorname{I}}[x]}{\sum_{j=1}^{12}  \gaussiand{\mu_j}{10^{-2}\operatorname{I}}[x]}
$.
In this case, the score is analytically available and no approximation is needed. We apply the proposed method with $k=20$ and the discretization chosen using the EDM scheduler \cite{karras2022elucidating} with $\rho=1$ between $0.002$ and $\noisesmooth$.
We choose $x=(\sqrt{2}, \sqrt{2})/2$ and ran the method with $\noisesmooth \in \{0.1, 0.2\}$ and with the potentials $\pot[x] = \lambda \entpot[x]$ with $\lambda \in \{0, 1, 10\}$. We observe that as $\noisesmooth$ increases, so does the zones of high probability of $\law{\approxbwdguidedstate{\pot}{T-t(\noisesmooth)}[T][Z_x]}$. But more importantly, the modes are further separated with increasing $\lambda$, meaning that the backward does guide the samples toward high confidence zones of the classifier.
We note however that for the biggest value of $\lambda$, we observe modes that were not observed for the case $\lambda = 0$. Thus this is expected, as in the limit $\lambda \rightarrow \infty$ all the center of the modes would be in the distribution, this can have unexpected effects on the final performance.

\textbf{CIFAR-10.} In order to test the proposed method using an off-the-shelf classifier, we consider the standard CIFAR-10 dataset and associated classification task \cite{krizhevsky2009learning}.
We considered the same score and classifier networks as in \cite{carlini2023certified} and used a
total of $20$ interpolation steps using the EDM scheduler with $\rho=1$ between $\noisesmooth$ and $\sigma_{\operatorname{\min}} (0.002)$.
We ran the experiments for $\noisesmooth \in \{0.25, 0.5, 0.75, 1.00\}$ and for $\pot = \lambda \entpot$ with $\lambda \in \{0, 1, 100\}$. The results are presented at \Cref{fig:toy+CIFAR}. \cref{fig:toy+CIFAR} shows that increasing $\lambda$ improves significantly the overall certified accuracy.
It also shows that choosing high $\lambda$ values can have a negative effect. We show in \cref{fig:cifar10:taucurve:peralg:persigma} the evolution of the same curves but for each value of $\noisesmooth$.

\textbf{Imagenet.} We tested the proposed approach in the higher dimensional Imagenet dataset and classification tasks \cite{deng2009imagenet}.
We apply the proposed method with $\noisesmooth = 3$, different levels of $\lambda$ for $10$ randomly draw test set images.
One of the samples is shown in \cref{fig:imagenet} and the others in \cref{fig:imagenet:extra:8458,fig:imagenet:extra:10004,fig:imagenet:extra:20594,fig:imagenet:extra:22891,fig:imagenet:extra:30239,fig:imagenet:extra:37959,fig:imagenet:extra:77511,fig:imagenet:extra:79553,fig:imagenet:extra:94899,fig:imagenet:extra:97616}.
\NewDocumentCommand{\imagenetrow}{m m O{.17}}{
    \includegraphics[width=#3\textwidth]{images/imagenet/#1_original.jpg}
    &
    \includegraphics[width=#3\textwidth]{images/imagenet/#1_#2_noised.jpg}
    &
    \includegraphics[width=#3\textwidth]{images/imagenet/#1_#2_unguided.jpg}
    &
    \includegraphics[width=#3\textwidth]{images/imagenet/#1_#2_guided.jpg}
    &
    \includegraphics[width=#3\textwidth]{images/imagenet/#1_#2_guided_v2.jpg}
}
\begin{figure}[H]
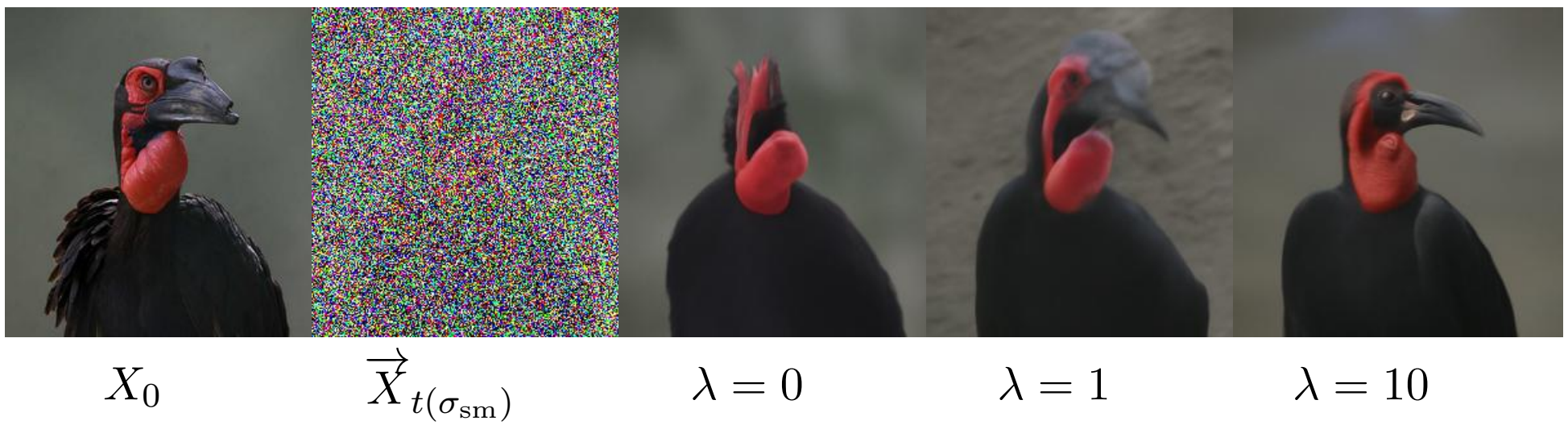

    \centering
    \begin{tabular}{
    >{\centering\arraybackslash} m{2.1cm} 
    >{\centering\arraybackslash} m{2.1cm} 
    >{\centering\arraybackslash} m{2.1cm} 
    >{\centering\arraybackslash} m{2.1cm} 
    >{\centering\arraybackslash} m{2.1cm}}%
    \imagenetrow{8458}{0}[.17] \\
    $X_0$ & $\ora X_{t(\noisesmooth)}$ & $\lambda = 0$ & $\lambda=1$ & $\lambda=10$
    \end{tabular}
    \caption{Visualization of the projection procedure applied to a given noisy image from ImageNet.}
    \label{fig:imagenet}
\end{figure}
While the proposed method seems to behave accordingly, we use this dataset to highlight one of the main limitations of the method.
The { \it total sampling time} of the Markov chain defined by \eqref{eq:ddpm_dps_chain} is not impacted by choosing $\lambda = 0$ or $\lambda > 0$.
However, setting $\lambda > 0$ does impact the { \it memory footprint} of the procedure, as it now propagates gradient through the classifier { \it combined} with the score network.
This amounts to a considerable extension of the memory requirements, particularly when approximating the expectation in Randomized Smoothing, which usually uses a number of Monte Carlo samples of $10^4$.
It makes then unreasonable to replicate the experiments from \cite{carlini2023certified} on Imagenet and is thus a limitation of the proposed method.
\section{Conclusion \& Discussion}
\label{sec:conlusion}
In this work, we introduced classifier-guided diffusion denoising as a way to improve diffusion-denoised randomized smoothing. By using the entropy of the downstream classifier as a tilting potential, our approach steers denoised samples toward confident regions that allow to provide improve certificate. We provide both theoretical and empirical evidence for the usefulness of our method. Nevertheless, we note that proposed method requires a considerable augmentation of the available GPU memory to compute the same expectation estimation as the method proposed in \cite{carlini2023certified}.
While this can be reasonable for some models, it might be a bottleneck when using large architectures.
A possible solution for such problem would be to use the entropy of { \it another} smaller classifier for the guidance part. One would probably need to make sure that both classifiers are aligned or use a distillation-based approach. Another possible solution is to consider learning $\doobh{\sigma}$ following \cite{bergmeister2026reinforce} instead of using the {\dps} approximation, which would then bypass gradient calculations and rely only on evaluation of Neural networks. While this would need a training phase, it could lead to considerable lower GPU memory usage for the inference of the randomized smoothing classifiers. 


\bibliographystyle{plainnat}
\bibliography{25-certified_score_bib}

\newpage
\appendix
\section{Technical results}
\label{sec:technical}
\subsection{Proof of Lemma~\ref{lem:tilting-derivative-integrated}}
Let $A_y^\lambda(z)=\int_{\classregion{y}[\pred]}\exp(\lambda\entpot(u))\bwdkern{T-t(\noisesmooth)}{T}[\scalefn{t(\noisesmooth)}z][\rmd u]$.  Then, $\tiltedclassmass{\lambda \pot_1}{y}[z]=A_y^\lambda(z)/Z_\lambda(z)$ and
$$
\partial_\lambda A_y^\lambda(z)=\int_{\classregion{y}[\pred]}\pot_1(u)\exp(\lambda\entpot(u))\bwdkern{T-t(\noisesmooth)}{T}[\scalefn{t(\noisesmooth)}z][\rmd x]=A_y^\lambda(z)\tiltedcondloglik{\lambda \pot}{y}[z],
$$
and similarly
$$
\partial_\lambda Z_\lambda(z)=Z_\lambda(z)\tiltedloglik{\lambda \pot}[z].
$$
Therefore,
$$
\partial_\lambda \tiltedclassmass{\lambda \pot_1}{y}[z]=\frac{\partial_\lambda A_y^\lambda(z)}{Z_\lambda(z)}-\frac{A_y^\lambda(z)\partial_\lambda Z_\lambda(z)}{Z_\lambda(z)^2}=\tiltedclassmass{\lambda \pot_1}{y}[z]\left(\tiltedcondloglik{\lambda \pot_1}{y}[z]-\tiltedloglik{\lambda \pot_1}[z]\right),
$$
which concludes the proof.

\subsection{Proof of Proposition~\ref{prop:preservation-majority-gamma}}
Let $y\neq c_A$. By Lemma~\ref{lem:tilting-derivative-integrated},
$$
\partial_\lambda p_y^\lambda(x)=\PE{}{\partial_\lambda\tiltedclassmass{\lambda\entpot}{y}[Z_x]}=
\PE{}{\tiltedclassmass{\lambda\entpot}{y}[Z_x]\left(\tiltedcondloglik{\lambda\entpot}{y}[Z_x]-\tiltedloglik{\lambda\entpot}[Z_x]\right)}=\Gamma_y^\lambda(x).
$$
Therefore,
$$
\partial_\lambda\left(p_{c_A}^\lambda(x)-p_y^\lambda(x)\right)=\Gamma_{c_A}^\lambda(x)-\Gamma_y^\lambda(x)\geq 0,
$$
where the inequality follows from Assumption~\ref{ass:gap-dominance}. Therefore,
$$
p_{c_A}^\lambda(x)-p_y^\lambda(x) \geq p_{c_A}^0(x)-p_y^0(x).
$$
Since $c_A$ is the unique maximizer at $\lambda=0$, $p_{c_A}^0(x)>p_y^0(x)$,  which concludes the proof.

\subsection{Proof of Proposition~\ref{prop:radius-monotonicity-certified-margin}}

Let us first start with a preliminary Lemma. 

\begin{lemma}
\label{ass:binary-gap-dominance}
Assume $\vert \discrspace \vert = 2$ and that Assumption~\ref{ass:gap-dominance} holds. Let $x \in \rset^d$ and assume that $c_A =\argmax_{y\in\discrspace} p_y^0(x)$
is unique. Denote by $c_B$ the remaining class in $\discrspace$ after removing $c_A$. Then for every $\lambda\geq 0$, we have
$$
\mathbb{E}\left[\tiltedclassmass{\lambda \entpot}{c_A}[Z_x] \tiltedclassmass{\lambda \entpot}{c_B}[Z_x] \left(\tiltedcondloglik{\lambda \entpot}{c_A}[Z_x]-\tiltedcondloglik{\lambda \entpot}{c_B}[Z_x]\right)\right]\geq 0\eqsp.
$$
\end{lemma}

\begin{proof}
First note that, $\discrspace=\{c_A,c_B\}$. Hence by definition of $\tiltedclassmass{\lambda\entpot}[]{}$ and $ \tiltedloglik{\lambda\entpot}$, for any $\lambda \geq 0$ and $z \in \rset^d$ we have $\tiltedclassmass{\lambda\entpot}{c_A}[z]+\tiltedclassmass{\lambda\entpot}{c_B}[z]=1$ and 
\begin{equation}
\label{eq:binarysimplification}
\tiltedloglik{\lambda\entpot}[z] = \tiltedclassmass{\lambda\entpot}{c_A}[z]\tiltedcondloglik{\lambda\entpot}{c_A}[z]+ \tiltedclassmass{\lambda\entpot}{c_B}[z]\tiltedcondloglik{\lambda\entpot}{c_B}[z]\eqsp. 
\end{equation}
Therefore, substituting~\eqref{eq:binarysimplification} in the definition of $\Gamma_{c_A}^\lambda(x)$ (from Assumption~\ref{ass:gap-dominance}), we get 
\begin{align*}
\Gamma_{c_A}^\lambda(x) &\eqdef\PE{}{\tiltedclassmass{\lambda \entpot}{c_A}[Z_x]\left(\tiltedcondloglik{\lambda \entpot}{c_A}[Z_x] -\tiltedclassmass{\lambda\entpot}{c_A}[Z_x]\tiltedcondloglik{\lambda\entpot}{c_A}[Z_x] - \tiltedclassmass{\lambda\entpot}{c_B}[Z_x]\tiltedcondloglik{\lambda\entpot}{c_B}[Z_x] \right)}  \\
& \phantom{:}= \PE{}{\tiltedclassmass{\lambda \entpot}{c_A}[Z_x] \tiltedclassmass{\lambda \entpot}{c_B}[Z_x] \left(\tiltedcondloglik{\lambda \entpot}{c_A}[Z_x] -\tiltedcondloglik{\lambda\entpot}{c_B}[Z_x] \right)}
\end{align*}
Similarly, we can show that $\Gamma_{c_B}^\lambda(x) =-\Gamma_{c_A}^\lambda(x)$. Consequently, in the binary setting,
Assumption~\ref{ass:gap-dominance}, which requires
$\Gamma_{c_A}^\lambda(x) \geq \Gamma_{c_B}^\lambda(x)$, is equivalent to
$\Gamma_{c_A}^\lambda(x)\geq 0$. This concludes the proof. 
\end{proof}

We now prove the result using Lemma~\ref{ass:binary-gap-dominance}. In fact, by~\eqref{eq:binarysimplification} Lemma~\ref{lem:tilting-derivative-integrated}, 
\begin{align*} 
\partial_\lambda \tiltedclassmass{\lambda\entpot}{c_A}[z] &= \tiltedclassmass{\lambda\entpot}{c_A}[z] \left( \tiltedcondloglik{\lambda\entpot}{c_A}[z]- \tiltedloglik{\lambda\entpot}[z] \right) \\ 
&= \tiltedclassmass{\lambda\entpot}{c_A}[z]\tiltedclassmass{\lambda\entpot}{c_B}[z] \left( \tiltedcondloglik{\lambda\entpot}{c_A}[z]-\tiltedcondloglik{\lambda\entpot}{c_B}[z] \right)\eqsp. 
\end{align*}
By \eqref{eq:def:guided-proba} and Lemma~\ref{ass:binary-gap-dominance}, 
$$
\partial_\lambda p_{c_A}^\lambda(x)  = \PE{}{ \tiltedclassmass{\lambda\entpot}{c_A}[Z_x]\tiltedclassmass{\lambda\entpot}{c_B}[Z_x] \left( \tiltedcondloglik{\lambda\entpot}{c_A}[Z_x]-\tiltedcondloglik{\lambda\entpot}{c_B}[Z_x] \right) } \geq 0\eqsp. 
$$
Therefore, $\lambda\mapsto p_{c_A}^\lambda(x)$ is nondecreasing and  $\lambda\mapsto p_{c_B}^\lambda(x)$ is nonincreasing. Moreover, since by definition of $c_A$ $p_{c_A}^0(x)>p_{c_B}^0(x)$, we have, for every $\lambda \geq 0$, 
$$ 
p_{c_A}^\lambda(x) \geq p_{c_A}^0(x) > p_{c_B}^0(x) \geq p_{c_B}^\lambda(x)\eqsp. 
$$ 
Consequently, $\argmax_{y \in \discrspace}p_{c_A}^{\lambda}(x) =  c_A$ for every $\lambda \geq 0$. 

In addition, since for all $u$, $\Phi^{-1}(1-u)=-\Phi^{-1}(u)$, $\radius_\lambda(x) = \noisesmooth \Phi^{-1}(p_{c_A}^\lambda(x))$. For all $\lambda$ such that $p_{c_A}^\lambda(x)\in(0,1)$, 
$$
\partial_\lambda\radius_\lambda(x) = \noisesmooth \frac{ \partial_\lambda p_{c_A}^\lambda(x) }{ \phi\left( \Phi^{-1}\left(p_{c_A}^\lambda(x)\right) \right) }\eqsp. 
$$ 
It follows that $\partial_\lambda\radius_\lambda(x) \geq 0$, which concludes the proof.
\newpage 

\section{Algorithms missing from the main document}
\label{sec:algo}

\begin{algorithm}[!ht]
\caption{Sampling the guided base classifier under Gaussian noise}
\label{alg:sample-guided}
\begin{algorithmic}[1]
\Function{SampleGuided}{$h_{\theta,\lambda,\varphi},x,n,\noisesmooth$}
    \State $\mathrm{counts}\gets(0,\ldots,0)\in\{0,\ldots,n\}^{K}$
    \For{$i=1,\ldots,n$}
        \State Sample $\eps_i\sim\Normal(0,\noisesmooth^2\Id_d)$
        \State $y_i\gets h_{\theta,\lambda,\varphi}(x+\eps_i)$
        \State $\mathrm{counts}[y_i] \gets \mathrm{counts}[y_i]+1$
    \EndFor
    \State \Return $\mathrm{counts}$
\EndFunction
\end{algorithmic}
\end{algorithm}
\begin{algorithm}[!ht]
\caption{Prediction with the guided smoothed classifier}
\label{alg:predict-guided}
\begin{algorithmic}[1]
\Function{PredictGuided}{$h_{\theta,\lambda,\varphi},x,n,\noisesmooth,\alpha$}
    \State $\mathrm{counts}\gets\Call{SampleGuided}{h_{\theta,\lambda,\varphi},x,n,\noisesmooth}$
    \State $\hat c_A,\hat c_B \gets \text{indices of the two largest entries of }\mathrm{counts}$
    \State $n_A\gets\mathrm{counts}[\hat c_A]$
    \State $n_B\gets\mathrm{counts}[\hat c_B]$
    \State $p_{\mathrm{val}}\gets\Call{BinomPValue}{n_A,n_A+n_B,1/2}$
    \If{$p_{\mathrm{val}}\leq\alpha$}
        \State \Return $\hat c_A$
        \Else
        \State \Return \textsc{Abstain}
    \EndIf
\EndFunction
\end{algorithmic}
\end{algorithm}

\newpage

\section{Further details for the numerical experiments.}
\subsection{Architecture details}
We follow for both CIFAR10 and ImageNet datasets the denoisers and the classifiers used in \cite{carlini2023certified}. Therefore, for CIFAR-10 we used the denoiser available at hugging face under the tag `google/ddpm-cifar-10-32` and a ViT classifier finetuned to CIFAR-10 from a model trained on ImageNet and available at Hugging Face under the tag `aaraki
/
vit-base-patch16-224-in21k-finetuned-cifar10`. For Imagenet, we used the unconditional denoiser network proposed in \cite{dhariwal2021diffusion} and the "beit-large-patch16-512" classifier proposed in \cite{bao2021beit}.

\subsection{Plots for CIFAR 10}
We show in \cref{fig:cifar10:taucurve:peralg:persigma} the evolution of certified accuracy for a given radius for all configurations tested in the CIFAR 10 case.
\begin{figure}[!ht]
    \begin{tabular}{ccc}
        \begin{tikzpicture}[line cap=round]
            \begin{axis}[
                domain=1:3,samples=80,
                xmin=0, xmax=3.5,
                ymin=0, ymax=1,
                axis lines=center,
                anchor=center,x=1.0cm,y=4cm, 
                axis lines=middle,
                    axis line style={->},
                    x label style={at={(axis description cs:0.5,-0.1)},anchor=north},
                    y label style={at={(axis description cs:-0.1,.5)},rotate=90,anchor=south},
                grid=both,
                xlabel=Radius,
                ]
                \addplot[thick,yellow] table [x=tau, y=certified_accuracy, col sep=comma]{plots/cifar10/certified_accuracy_l2radius/Certified_0.25.csv};
                \addlegendentry{$\noisesmooth=0.25$}
                \addplot[thick,orange] table [x=tau, y=certified_accuracy, col sep=comma]{plots/cifar10/certified_accuracy_l2radius/Certified_0.50.csv};
                \addlegendentry{$\noisesmooth=0.5$}
                \addplot[thick,red] table [x=tau, y=certified_accuracy, col sep=comma]{plots/cifar10/certified_accuracy_l2radius/Certified_0.75.csv};
                \addlegendentry{$\noisesmooth=0.75$}
                \addplot[thick,purple] table [x=tau, y=certified_accuracy, col sep=comma]{plots/cifar10/certified_accuracy_l2radius/Certified_1.00.csv};
                \addlegendentry{$\noisesmooth=1.00$}
            \end{axis}
        \end{tikzpicture}%
        &%
        \begin{tikzpicture}[line cap=round]
        \begin{axis}[
            domain=1:3,samples=80,
            xmin=0, xmax=3.5,
            ymin=0, ymax=1,
            axis lines=center,
            anchor=center,x=1.0cm,y=4cm, 
            axis lines=middle,
                axis line style={->},
                x label style={at={(axis description cs:0.5,-0.1)},anchor=north},
                y label style={at={(axis description cs:-0.2,.5)},rotate=90,anchor=south},
            grid=both,
            ylabel=Certified accuracy,
            xlabel=Radius,
            ]
            \addplot[thick,yellow] table [x=tau, y=certified_accuracy, col sep=comma]{plots/cifar10/certified_accuracy_l2radius/DPS_1_0.25.csv};
            \addlegendentry{$\noisesmooth=0.25$}
            \addplot[thick,orange] table [x=tau, y=certified_accuracy, col sep=comma]{plots/cifar10/certified_accuracy_l2radius/DPS_1_0.50.csv};
            \addlegendentry{$\noisesmooth=0.5$}
            \addplot[thick,red] table [x=tau, y=certified_accuracy, col sep=comma]{plots/cifar10/certified_accuracy_l2radius/DPS_1_0.75.csv};
            \addlegendentry{$\noisesmooth=0.75$}
            \addplot[thick,purple] table [x=tau, y=certified_accuracy, col sep=comma]{plots/cifar10/certified_accuracy_l2radius/DPS_1_1.00.csv};
            \addlegendentry{$\noisesmooth=1.00$}
        \end{axis}
        \end{tikzpicture}
        &
        \begin{tikzpicture}[line cap=round]
            \begin{axis}[
                domain=1:3,samples=80,
                xmin=0, xmax=3.5,
                ymin=0, ymax=1,
                axis lines=center,
                anchor=center,x=1.0cm,y=4cm, 
                axis lines=middle,
                    axis line style={->},
                    x label style={at={(axis description cs:0.5,-0.1)},anchor=north},
                    y label style={at={(axis description cs:-0.1,.5)},rotate=90,anchor=south},
                grid=both,
                xlabel=Radius,
                ]
                \addplot[thick,yellow] table [x=tau, y=certified_accuracy, col sep=comma]{plots/cifar10/certified_accuracy_l2radius/DPS_100_0.25.csv};
                \addlegendentry{$\noisesmooth=0.25$}
                \addplot[thick,orange] table [x=tau, y=certified_accuracy, col sep=comma]{plots/cifar10/certified_accuracy_l2radius/DPS_100_0.50.csv};
                \addlegendentry{$\noisesmooth=0.5$}
                \addplot[thick,red] table [x=tau, y=certified_accuracy, col sep=comma]{plots/cifar10/certified_accuracy_l2radius/DPS_100_0.75.csv};
                \addlegendentry{$\noisesmooth=0.75$}
                \addplot[thick,purple] table [x=tau, y=certified_accuracy, col sep=comma]{plots/cifar10/certified_accuracy_l2radius/DPS_100_1.00.csv};
                \addlegendentry{$\noisesmooth=1.00$}
            \end{axis}
        \end{tikzpicture}%
        \\
        $\lambda=0$ & $\lambda=1$ & $\lambda=100$ 
    \end{tabular}
    \caption{CIFAR 10 with $\pot=\lambda \entpot$ for different $\noisesmooth$ and $\lambda$.}
    \label{fig:cifar10:taucurve:peralg:persigma}
\end{figure}
\subsection{Plots ImageNet}
\begin{figure}[H]
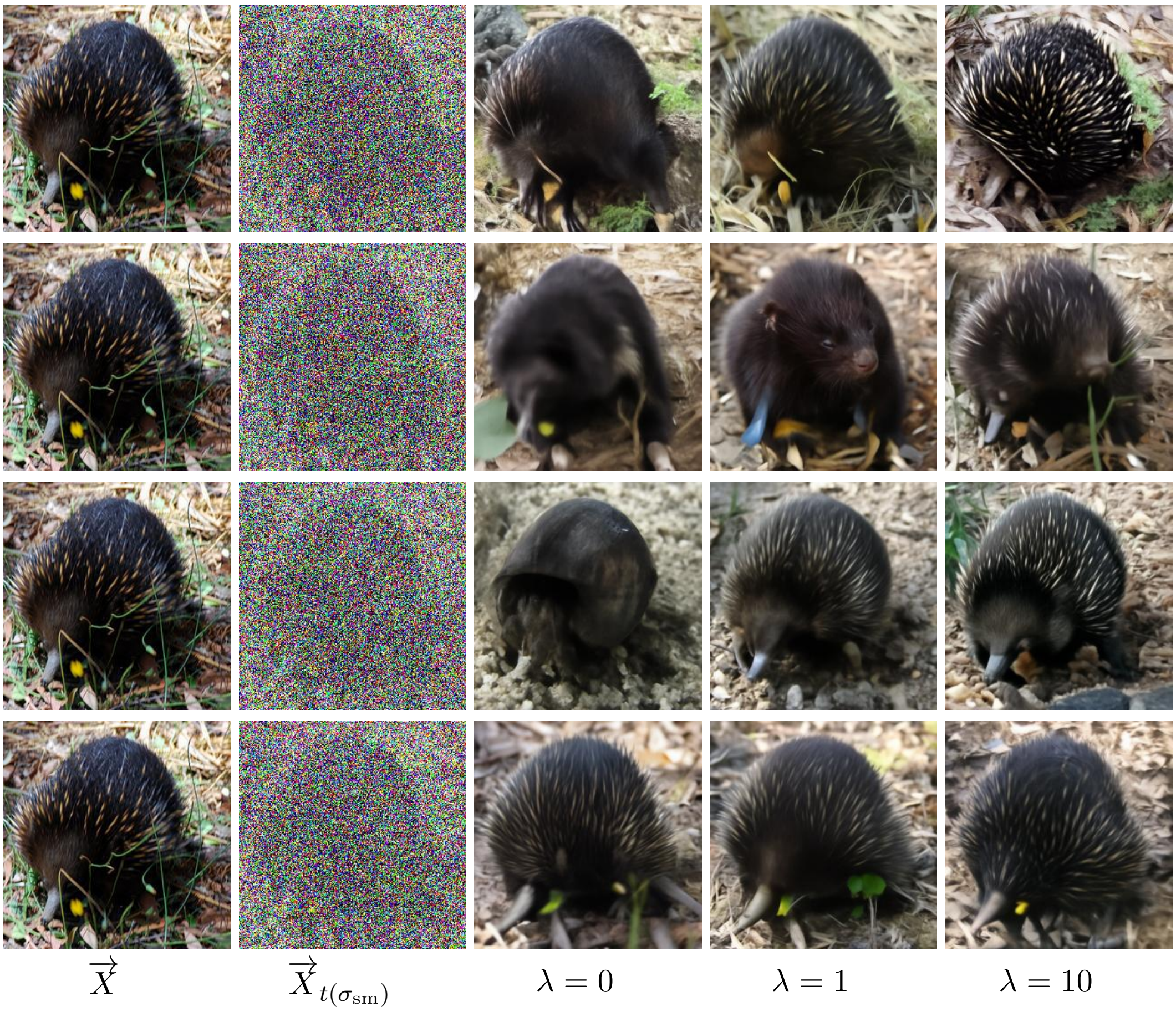

    \centering
    \begin{tabular}{
    >{\centering\arraybackslash} m{.15\textwidth} 
    >{\centering\arraybackslash} m{.15\textwidth} 
    >{\centering\arraybackslash} m{.15\textwidth} 
    >{\centering\arraybackslash} m{.15\textwidth} 
    >{\centering\arraybackslash} m{.15\textwidth} }%
    \imagenetrow{37959}{0} \\
    \imagenetrow{37959}{1} \\
    \imagenetrow{37959}{2} \\
    \imagenetrow{37959}{3} \\
    $\ora X$ & $\ora X_{t(\noisesmooth)}$ & $\lambda = 0$ & $\lambda=1$ & $\lambda=10$
    \end{tabular}
    \caption{Visualization of Imagenet on other images}
    \label{fig:imagenet:extra:37959}
\end{figure}

We selected $10$ random images $\{X_0^{1}, \cdots, X_0^{10}\}$ in the test set of ImageNet and generated for each image $4$ noised images $\fwdstate_{t(\noisesmooth)}^{i, j} = X_0^{i} + \noisesmooth Z^{j}$ with 
$\noisesmooth=3$. We then sample reconstructions according to $\tiltedbwdkern{\pot}{T-t(\noisesmooth)}{T}(\fwdstate_{t(\noisesmooth)}^{i, j})$ for $\pot=\lambda\entpot$ with $\lambda \in \{0, 1, 10\}$. The results are shown in \cref{fig:imagenet:extra:8458,fig:imagenet:extra:10004,fig:imagenet:extra:20594,fig:imagenet:extra:22891,fig:imagenet:extra:30239,fig:imagenet:extra:37959,fig:imagenet:extra:77511,fig:imagenet:extra:79553,fig:imagenet:extra:94899,fig:imagenet:extra:97616}.
\begin{figure}[H]
    \centering
    \begin{tabular}{
    >{\centering\arraybackslash} m{.15\textwidth} 
    >{\centering\arraybackslash} m{.15\textwidth}
    >{\centering\arraybackslash} m{.15\textwidth}
    >{\centering\arraybackslash} m{.15\textwidth}
    >{\centering\arraybackslash} m{.15\textwidth}}%
    \imagenetrow{8458}{0} \\
    \imagenetrow{8458}{1} \\
    \imagenetrow{8458}{2} \\
    \imagenetrow{8458}{3} \\
    $\ora X$ & $\ora X_{t(\noisesmooth)}$ & $\lambda = 0$ & $\lambda=1$ & $\lambda=10$
    \end{tabular}
    \caption{Visualization of Imagenet on other images}
    \label{fig:imagenet:extra:8458}
\end{figure}
\begin{figure}[H]
    \centering
    \begin{tabular}{
    >{\centering\arraybackslash} m{.15\textwidth} 
    >{\centering\arraybackslash} m{.15\textwidth} 
    >{\centering\arraybackslash} m{.15\textwidth} 
    >{\centering\arraybackslash} m{.15\textwidth} 
    >{\centering\arraybackslash} m{.15\textwidth} }%
    \imagenetrow{10004}{0} \\
    \imagenetrow{10004}{1} \\
    \imagenetrow{10004}{2} \\
    \imagenetrow{10004}{3} \\
    $\ora X$ & $\ora X_{t(\noisesmooth)}$ & $\lambda = 0$ & $\lambda=1$ & $\lambda=10$
    \end{tabular}
    \caption{Visualization of Imagenet on other images}
    \label{fig:imagenet:extra:10004}
\end{figure}
\begin{figure}[H]
    \centering
    \begin{tabular}{
    >{\centering\arraybackslash} m{.15\textwidth} 
    >{\centering\arraybackslash} m{.15\textwidth} 
    >{\centering\arraybackslash} m{.15\textwidth} 
    >{\centering\arraybackslash} m{.15\textwidth} 
    >{\centering\arraybackslash} m{.15\textwidth} }%
    \imagenetrow{20594}{0} \\
    \imagenetrow{20594}{1} \\
    \imagenetrow{20594}{2} \\
    \imagenetrow{20594}{3} \\
    $\ora X$ & $\ora X_{t(\noisesmooth)}$ & $\lambda = 0$ & $\lambda=1$ & $\lambda=10$
    \end{tabular}
    \caption{Visualization of Imagenet on other images}
    \label{fig:imagenet:extra:20594}
\end{figure}
\begin{figure}[H]
    \centering
    \begin{tabular}{
    >{\centering\arraybackslash} m{.15\textwidth} 
    >{\centering\arraybackslash} m{.15\textwidth} 
    >{\centering\arraybackslash} m{.15\textwidth} 
    >{\centering\arraybackslash} m{.15\textwidth} 
    >{\centering\arraybackslash} m{.15\textwidth} }%
    \imagenetrow{22891}{0} \\
    \imagenetrow{22891}{1} \\
    \imagenetrow{22891}{2} \\
    \imagenetrow{22891}{3} \\
    $\ora X$ & $\ora X_{t(\noisesmooth)}$ & $\lambda = 0$ & $\lambda=1$ & $\lambda=10$
    \end{tabular}
    \caption{Visualization of Imagenet on other images}
    \label{fig:imagenet:extra:22891}
\end{figure}
\begin{figure}[H]
    \centering
    \begin{tabular}{
    >{\centering\arraybackslash} m{.15\textwidth} 
    >{\centering\arraybackslash} m{.15\textwidth} 
    >{\centering\arraybackslash} m{.15\textwidth} 
    >{\centering\arraybackslash} m{.15\textwidth} 
    >{\centering\arraybackslash} m{.15\textwidth} }%
    \imagenetrow{30239}{0} \\
    \imagenetrow{30239}{1} \\
    \imagenetrow{30239}{2} \\
    \imagenetrow{30239}{3} \\
    $\ora X$ & $\ora X_{t(\noisesmooth)}$ & $\lambda = 0$ & $\lambda=1$ & $\lambda=10$
    \end{tabular}
    \caption{Visualization of Imagenet on other images}
    \label{fig:imagenet:extra:30239}
\end{figure}
\begin{figure}[H]
    \centering
    \begin{tabular}{
    >{\centering\arraybackslash} m{.15\textwidth} 
    >{\centering\arraybackslash} m{.15\textwidth} 
    >{\centering\arraybackslash} m{.15\textwidth} 
    >{\centering\arraybackslash} m{.15\textwidth} 
    >{\centering\arraybackslash} m{.15\textwidth} }%
    \imagenetrow{77511}{0} \\
    \imagenetrow{77511}{1} \\
    \imagenetrow{77511}{2} \\
    \imagenetrow{77511}{3} \\
    $\ora X$ & $\ora X_{t(\noisesmooth)}$ & $\lambda = 0$ & $\lambda=1$ & $\lambda=10$
    \end{tabular}
    \caption{Visualization of Imagenet on other images}
    \label{fig:imagenet:extra:77511}
\end{figure}
\begin{figure}[H]
    \centering
    \begin{tabular}{
    >{\centering\arraybackslash} m{.15\textwidth} 
    >{\centering\arraybackslash} m{.15\textwidth} 
    >{\centering\arraybackslash} m{.15\textwidth} 
    >{\centering\arraybackslash} m{.15\textwidth} 
    >{\centering\arraybackslash} m{.15\textwidth} }%
    \imagenetrow{79553}{0} \\
    \imagenetrow{79553}{1} \\
    \imagenetrow{79553}{2} \\
    \imagenetrow{79553}{3} \\
    $\ora X$ & $\ora X_{t(\noisesmooth)}$ & $\lambda = 0$ & $\lambda=1$ & $\lambda=10$
    \end{tabular}
    \caption{Visualization of Imagenet on other images}
    \label{fig:imagenet:extra:79553}
\end{figure}
\begin{figure}[H]
    \centering
    \begin{tabular}{
    >{\centering\arraybackslash} m{.15\textwidth} 
    >{\centering\arraybackslash} m{.15\textwidth} 
    >{\centering\arraybackslash} m{.15\textwidth} 
    >{\centering\arraybackslash} m{.15\textwidth} 
    >{\centering\arraybackslash} m{.15\textwidth} }%
    \imagenetrow{94899}{0} \\
    \imagenetrow{94899}{1} \\
    \imagenetrow{94899}{2} \\
    \imagenetrow{94899}{3} \\
    $\ora X$ & $\ora X_{t(\noisesmooth)}$ & $\lambda = 0$ & $\lambda=1$ & $\lambda=10$
    \end{tabular}
    \caption{Visualization of Imagenet on other images}
    \label{fig:imagenet:extra:94899}
\end{figure}
\begin{figure}[H]
    \centering
    \begin{tabular}{
    >{\centering\arraybackslash} m{.15\textwidth} 
    >{\centering\arraybackslash} m{.15\textwidth} 
    >{\centering\arraybackslash} m{.15\textwidth} 
    >{\centering\arraybackslash} m{.15\textwidth} 
    >{\centering\arraybackslash} m{.15\textwidth} }%
    \imagenetrow{97616}{0} \\
    \imagenetrow{97616}{1} \\
    \imagenetrow{97616}{2} \\
    \imagenetrow{97616}{3} \\
    $\ora X$ & $\ora X_{t(\noisesmooth)}$ & $\lambda = 0$ & $\lambda=1$ & $\lambda=10$
    \end{tabular}
    \caption{Visualization of Imagenet on other images}
    \label{fig:imagenet:extra:97616}
\end{figure}
\end{document}